\pdfoutput=1
\documentclass[preprint,12pt,nopreprintline]{elsarticle}
\usepackage{amssymb,amsmath,booktabs,url,float,array,graphicx}

\usepackage[pdfencoding=auto]{hyperref}
\begin{document}
\begin{frontmatter}
\title{Tolerance-Aware Reservoir Property Prediction from Wireline Logs:\\Representation Complementarity, Decision Sensitivity, and Offline Transfer}
\author[aff1]{Minjie Chen\fnref{fn1}}
\author[aff2]{Jiawei Xin\fnref{fn1}}
\author[aff1]{Chengfeng Wu}
\author[aff3]{Linzhu Li\corref{cor1}}
\ead{LL3256@nyu.edu}

\fntext[fn1]{These authors contributed equally to this work.}
\cortext[cor1]{Corresponding author (ORCID: 0000-0002-9076-5853).}

\affiliation[aff1]{organization={PetroChina Southwest Oil \& Gasfield Company},city={Chengdu},postcode={610051},country={China}}
\affiliation[aff2]{organization={China Telecom Corporation Limited Beijing Branch},city={Beijing},country={China}}
\affiliation[aff3]{organization={Civil, Urban \& Environmental Engineering Department, New York University},addressline={6 MetroTech Center},city={Brooklyn},state={NY},postcode={11201},country={USA}}
\begin{abstract}
Predicting petrophysical reservoir properties from wireline logs requires handling both continuous regression targets and discrete default-state intervals under operational metrics that often depart from standard squared-error loss. Here, we develop and evaluate a modular prediction framework that combines target-specific gradient-boosted decision trees, whole-well deep sequence networks, conditional target distribution estimation, and metric-aligned action decoding. We test this framework on two field-measured wireline benchmarks: the public North Sea Volve/PDDA dataset (nine training wells and four test wells) and an internal industrial dataset comprising 80 development wells and ten blind test wells (94 evaluated boreholes in total). On the public Volve benchmark, a target-specific tree model paired with a joint water-saturation ($\mathrm{SW}$) gate achieves a pooled root-mean-squared error (RMSE) of 0.10619, improving upon both the five-log random-forest baseline (0.11082) and an 18-stage dual-backbone sequence pipeline trained from scratch (0.14695). On the internal industrial benchmark, hierarchical probabilistic fusion of tabular trees and sequence networks increases the five-fold well-grouped composite score from 80.88 to 81.63. To isolate module-level mechanisms and assess sensitivity to tuning choices, we perform controlled leave-one-module-out ablations, $2 \times 2$ interaction tests, and parameter sweeps across fusion weights, gating thresholds, external gating weights, and permeability quantile resolutions ($K \in \{30, 60, 120\}$) using frozen base learners and identical well-grouped folds. The results show that component contributions are strongly target-dependent: sequence distributions improve water-saturation estimation but are not selected for porosity regression, while the high-capacity sequence pipeline fails to transfer to the nine-well public regime. Overall, pairing metric-aligned decoding with representation-specific fusion yields stable, target-selective gains when matched to data scale, while defining clear transfer limits for complex sequence architectures in subsurface characterization. Core methodology, controlled ablations, and sensitivity analyses are presented in the main text; extended diagnostics and tables appear in the supplementary material.
\end{abstract}
\begin{keyword}
well logs \sep reservoir characterization \sep predictive distributions \sep gradient boosting \sep sensitivity analysis \sep well-grouped validation
\end{keyword}
\end{frontmatter}

\section{Introduction}
\label{sec:intro}
Quantitative estimation of petrophysical properties---primarily porosity ($\mathrm{POR}$), permeability ($\mathrm{PERM}$), and water saturation ($\mathrm{SW}$)---from wireline logs underpins exploration, formation evaluation, and reservoir modeling \cite{archie1942,wyllie1958,waxman1968}. Alongside classical rock-physics transforms and local core calibrations, machine learning has become a standard approach for mapping multi-sensor log responses to reservoir properties \cite{anifowose2017ensemble,almudhafar2017integrating,bressan2020evaluation}. Operational well-log datasets, however, often contain multimodal target distributions and discrete default-state values representing tight or non-reservoir intervals. In addition, field evaluation criteria frequently enforce bounded, asymmetric tolerance envelopes in which errors beyond a threshold receive zero credit. Under such metrics, point estimators trained for conditional mean squared error generally differ from the utility-maximizing prediction, making it advantageous to separate conditional distribution estimation from metric-aligned decision decoding.

A second modeling consideration is the distinct inductive bias of tabular versus sequence architectures. Gradient-boosted decision trees (GBDTs) are well suited to multivariate tabular regression over heterogeneous log suites \cite{prokhorenkova2018catboost,ke2017lightgbm}, whereas deep sequence networks such as temporal convolutional networks and U-Nets exploit vertical spatial context to capture stratigraphic layering, bed boundaries, and depositional cyclicity \cite{bai2018tcn,ronneberger2015unet}. Rather than treating sequence models as drop-in replacements for tree ensembles, we examine a hierarchical fusion scheme that combines tree-based value distributions with sequence-derived boundary gates prior to metric-aligned decoding. To evaluate how architectural capacity scales across data regimes, we also test a dual-backbone conditional-density sequence model (v4).

In applied machine-learning studies, model progress is often reported across successive generations in which architectures, feature sets, and hyperparameters change concurrently. While generational records summarize overall engineering progress, they confound the contributions of individual modules and leave unclear how sensitive reported gains are to tuning choices such as decision thresholds or discretization granularity. To address these questions, this study investigates three specific issues:
\begin{enumerate}[(i)]
\item Which model configurations achieve the highest accuracy under well-grouped offline validation across distinct geological regimes?
\item Under controlled leave-one-module-out ablations with frozen base learners, which components drive measurable improvements for each petrophysical target?
\item How stable are model rankings and performance gains across variations in fusion weights, gating thresholds, and target discretization resolutions?
\end{enumerate}

The main contributions of this work are threefold:
\begin{enumerate}
\item A modular, metric-aligned petrophysical framework that decouples discrete default-state gating, continuous quantile distribution estimation, and expected-utility action decoding.
\item A controlled ablation and interaction analysis using frozen base learners and shared well-grouped cross-validation folds, complemented by matched permeability bin-count retraining ($K \in \{30, 60, 120\}$) and parameter sensitivity sweeps.
\item A cross-regime empirical evaluation on both the public Volve/PDDA benchmark and an 80-well industrial dataset, characterizing where deep sequence pipelines fail to transfer to small borehole counts and documenting negative and neutral controls alongside positive results.
\end{enumerate}

\section{Related work}
\label{sec:related}
Gradient-boosted decision trees, notably CatBoost and LightGBM, are widely used for tabular wireline log interpretation \cite{ke2017lightgbm,prokhorenkova2018catboost} owing to their invariance to monotone feature scaling, native handling of missing measurements, and ability to capture non-linear cross-log interactions \cite{anifowose2017ensemble,almudhafar2017integrating}. In parallel, deep sequence architectures have been applied to well logs to capture vertical stratigraphic dependencies in synthetic curve generation \cite{zhang2018synthetic}, electrofacies classification \cite{imamverdiyev2019lithological}, and continuous reservoir property regression \cite{chen2020deep,tian2024novel}. Here, we evaluate how tabular trees and sequence networks partition these subtasks, comparing their relative effectiveness for local value regression and discrete boundary segmentation.

Translating probabilistic predictions into operational scalar outputs is a classical statistical decision problem \cite{berger1985,bishop2006,gneiting2007}. Whereas conditional expectation $\mathbb{E}[y \mid x]$ minimizes squared error and the conditional median minimizes absolute error, engineering metrics with bounded tolerance bands $\pm \delta$ generally favor distinct Bayes-optimal actions. Non-parametric quantile binning approximates skewed or multimodal posterior distributions without imposing parametric family assumptions \cite{gneiting2007}, though the bin resolution $K$ remains a hyperparameter whose effect on downstream utility requires empirical verification.

Evaluation design is equally critical in subsurface machine learning \cite{pan2010survey,phoon2025trustworthy}. Random depth-row splitting leaks vertically autocorrelated samples across training and validation sets, inflating apparent accuracy. Well-grouped cross-validation prevents intra-well leakage but does not capture inter-field distribution shifts or guarantee cross-basin generalization. Pairing internal well-grouped cross-validation with from-scratch evaluation on an open public benchmark therefore provides complementary evidence on transferability.

\section{Data, metrics and offline scope}
\label{sec:data}

\subsection{Two field-data layers}
Our evaluation spans two field-measured wireline logging benchmarks (Table~\ref{tab:data}). The public benchmark uses the North Sea Equinor Volve/PDDA dataset \cite{volve2018,pddasig2021}, with shale volume ($\mathrm{VSH}$), effective porosity ($\mathrm{PHIF}$), and water saturation ($\mathrm{SW}$) evaluated by pooled RMSE. The training split contains 318,967 depth rows across nine boreholes, of which 42,309 rows have complete labels for all three targets; the released test split contains 11,275 rows across four boreholes. Missing sensor channels are encoded via explicit missing-indicator flags without synthetic imputation, and permeability is not included in this benchmark. Because the four released test wells were accessed during earlier development, this layer serves as a public reproducibility and transfer assessment rather than an unseen blind test.

The internal industrial benchmark contains 80 development wells (730,268 depth rows) for training and cross-validation, plus ten blind test wells (95,948 depth rows). The target properties are porosity ($\mathrm{POR}$, in percent), permeability ($\mathrm{PERM}$, in $\mathrm{mD}$ on a logarithmic scale), and water saturation ($\mathrm{SW}$, in percent). Repeated baseline values---$\mathrm{POR}=0.1\%$, $\mathrm{PERM}=0.01\,\mathrm{mD}$, and $\mathrm{SW}=99.9\%$---are treated as dataset-specific default states rather than ordinary continuous regression points.

\begin{table}[htbp]
\centering
\caption{Comparison of the two offline field-data benchmarks. Metric values are not directly comparable across benchmarks because target definitions and scoring functions differ.}
\label{tab:data}
\resizebox{\linewidth}{!}{%
\begin{tabular}{lll}
\toprule
Dimension & Public Volve benchmark & Internal industrial benchmark \\
\midrule
Data origin & Measured logs, released labels & Measured logs, interpreted labels \\
Geological setting & Offshore North Sea (clastics) & Onshore deep basin (complex clastics) \\
Target parameters & $\mathrm{VSH}$, $\mathrm{PHIF}$, $\mathrm{SW}$ & $\mathrm{POR}$, $\mathrm{PERM}$, $\mathrm{SW}$ \\
Evaluation scope & 11,275 released-test rows (4 public wells) & 5-fold grouped OOF; 10 blind wells \\
Primary metric & Root-mean-squared error (RMSE) & Relative / log-ratio tolerance utility \\
Benchmark role & Public reproducibility and transfer & Complementarity and sensitivity analysis \\
\bottomrule
\end{tabular}%
}
\end{table}

\subsection{Evaluation metrics}
On the public Volve benchmark, predictions are clipped to the physical range $[0, 1]$ before computing the pooled RMSE:
\begin{equation}
\mathrm{RMSE} = \sqrt{\frac{1}{3} \sum_{t \in \{\mathrm{VSH}, \mathrm{PHIF}, \mathrm{SW}\}} \frac{1}{N_t} \sum_{i=1}^{N_t} (y_{t,i} - \hat{y}_{t,i})^2}.
\end{equation}

On the internal benchmark, per-sample accuracy is measured by bounded tolerance utilities. For $\mathrm{POR}$ and $\mathrm{SW}$, relative-error tolerances are set to $\delta_{\mathrm{POR}} = 0.08$ and $\delta_{\mathrm{SW}} = 0.05$:
\begin{equation}
U_t(a, y) = \max\left(0,\, 1 - \frac{|a - y|}{\delta_t (|y| + 10^{-5})}\right), \quad t \in \{\mathrm{POR}, \mathrm{SW}\}.
\end{equation}
For permeability ($\mathrm{PERM}$), which spans multiple orders of magnitude, utility is evaluated on a base-10 logarithmic scale:
\begin{equation}
U_{\mathrm{PERM}}(a, y) = \max\left(0,\, 1 - |\log_{10}(a/y)|\right), \quad a,y>0.
\end{equation}
The composite benchmark score $S$ is a weighted average across targets:
\begin{equation}
S = 100 \left(0.30\,\bar{U}_{\mathrm{POR}} + 0.35\,\bar{U}_{\mathrm{PERM}} + 0.35\,\bar{U}_{\mathrm{SW}}\right),
\end{equation}
where $\bar{U}_t$ is the mean utility for target $t$ across valid depth rows. An exact prediction attains $U=1.0$, utility decreases linearly to zero at the tolerance boundary $\pm \delta$, and errors beyond the boundary receive zero credit.

\subsection{Benchmark scope and operational framework}
Across the internal development, internal blind, and public released-test splits, evaluation covers 94 boreholes and more than 830,000 depth rows, supplemented by nine public training wells. The workflow targets post-drilling formation evaluation and quantitative reservoir characterization from multi-sensor wireline logs. Domain knowledge enters through rock-physics feature engineering, physical range bounds, and default-state stratification; Supplementary Section~\ref{sec:supp-exploratory} further examines sensitivity to synthetic sensor gain and offset perturbations. Together, well-grouped cross-validation, public from-scratch reproduction, and historical blind records provide an empirical foundation for modular model selection and metric-aligned decoding.

\section{Methods}
\label{sec:methods}

\begin{figure}[t]
\centering
\includegraphics[width=\textwidth]{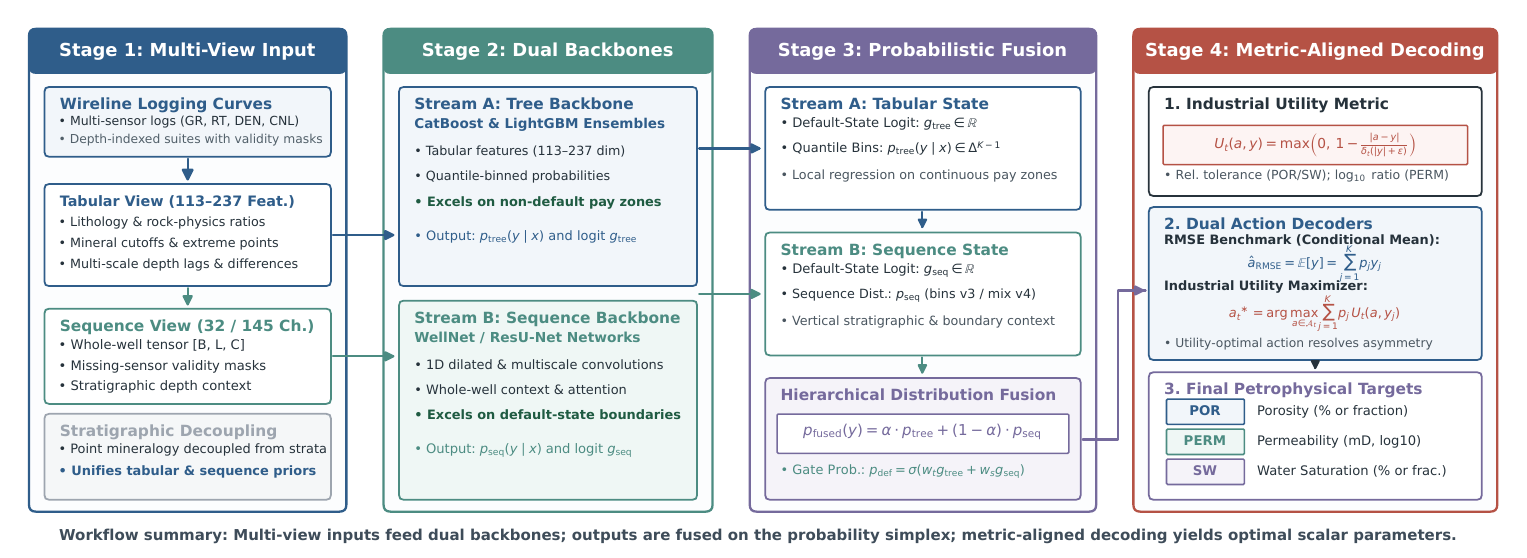}
\caption{Overview of the modular prediction workflow. Multi-view wireline log inputs feed tabular GBDT ensembles and deep sequence networks; predicted distributions and default-state gates are combined on the probability simplex before metric-aligned action decoding.}
\label{fig:method-overview}
\end{figure}

Figure~\ref{fig:method-overview} summarizes the overall prediction workflow. To track the incremental effect of model design choices, we organize experiments across four generations: a two-stage CatBoost baseline (v1), a target-specific GBDT baseline with quantile-binned decoding (v2), a hierarchical tree--sequence fusion model (v3), and a dual-backbone conditional-density sequence architecture (v4).

\subsection{Target-specific trees and metric-aligned decoding}
The internal industrial dataset provides depth-indexed wireline and directional suites comprising gamma ray ($\mathrm{GR}$), photoelectric factor ($\mathrm{PE}$), spontaneous potential ($\mathrm{SP}$), caliper ($\mathrm{CAL}$), acoustic slowness ($\mathrm{AC}$), bulk density ($\mathrm{DEN}$), neutron porosity ($\mathrm{CNL}$), shallow and deep resistivities ($\mathrm{RXO}$, $\mathrm{RT}$), borehole deviation and azimuth ($\mathrm{DEVI}$, $\mathrm{AZIM}$), bit size ($\mathrm{BIT}$), and casing ($\mathrm{CASE}$, excluded from modeling). Tabular GBDT models operate on two engineered feature sets. The 113-feature baseline set (v1) combines the non-casing raw curves, logarithmic transforms ($\mathrm{GR}$, $\mathrm{RXO}$, $\mathrm{RT}$), missing-sensor indicators, rock-physics ratios and products, well-level summary statistics, and multi-scale rolling windows of 9, 51, and 201 samples. The 237-feature enhanced set (v2) expands this representation with within-well quantile normalizations, rolling residuals, local depth slopes, and explicit petrophysical proxies, including density and sonic porosities, neutron--density separation, gamma-ray shale index, an Archie proxy, and an invasion resistivity contrast.

For each reservoir property, continuous non-default training labels are transformed---$\log(1 + \mathrm{POR})$, $\log_{10}\mathrm{PERM}$, and untransformed $\mathrm{SW}$---and discretized into $K$ empirical quantile bins (default $K = 80$, $60$, and $60$, respectively). The GBDT ensemble predicts a categorical bin probability vector $\mathbf{p} = [p_1, \dots, p_K]^\top$, with representative bin values $y_j$. Given a utility function $U_t(a, y)$ and a discrete candidate action grid $\mathcal{A}_t$ spanning the empirical bin support (800 points on the internal benchmark---log-uniform for $\mathrm{POR}$ and $\mathrm{PERM}$, uniform for $\mathrm{SW}$---and 600 points on Volve), the Bayes-optimal point prediction $a_t^*$ maximizes expected utility:
\begin{equation}
a_t^* = \arg\max_{a \in \mathcal{A}_t} \sum_{j=1}^K p_j \, U_t(a, y_j).
\end{equation}
Under quadratic RMSE loss, this decision rule reduces to the posterior mean $\hat{a}_{\mathrm{RMSE}} = \sum_{j=1}^K p_j y_j$. Dedicated gating classifiers estimate the probability of discrete default states, allowing default atoms and continuous conditional distributions to be combined probabilistically prior to action decoding.

\subsection{Whole-well sequence models and hierarchical fusion}
\begin{figure}[H]
\centering
\includegraphics[width=.96\textwidth]{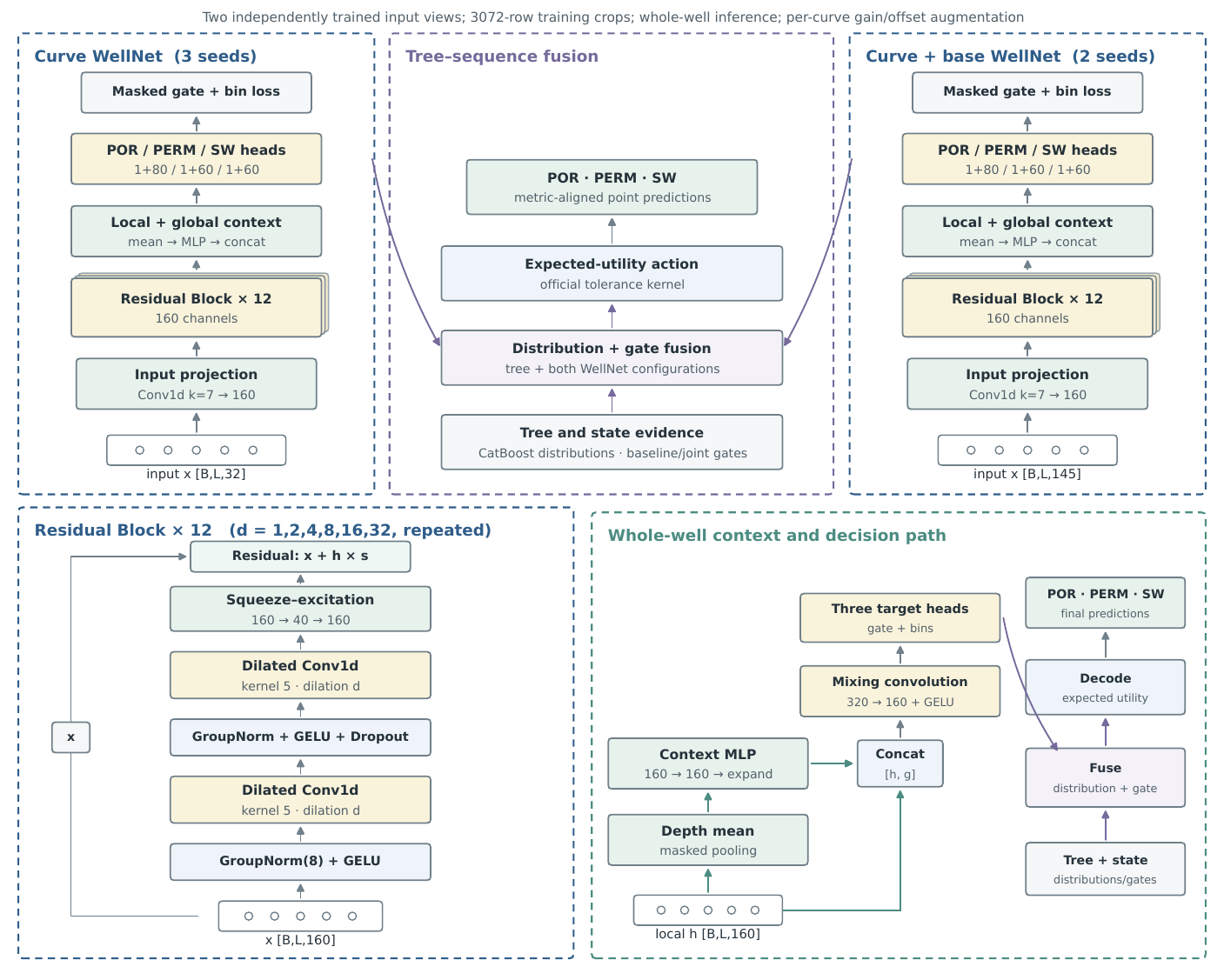}
\caption{Architecture of the v3 WellNet sequence network and hierarchical tree--sequence fusion pipeline. Top panels illustrate the two input views and probabilistic fusion path; bottom panels detail the dilated residual block, Squeeze-and-Excitation recalibration, and whole-well context aggregation.}
\label{fig:v3-architecture}
\end{figure}

The v3 sequence component uses two independently trained WellNet variants: a 32-channel raw-curve model and a 145-channel model combining curves with engineered base features. Specifically, the 32-channel tensor combines globally robust-scaled, within-well robust-scaled, and validity-mask channels for ten logging curves ($\mathrm{GR}$, $\mathrm{PE}$, $\mathrm{SP}$, $\mathrm{CAL}$, $\mathrm{AC}$, $\mathrm{DEN}$, $\mathrm{CNL}$, $\mathrm{RXO}$, $\mathrm{RT}$, and $\mathrm{DEVI}$, with resistivities on a $\log_{10}$ scale) alongside relative and absolute depth, whereas the 145-channel variant appends all 113 scaled base tabular features. Each WellNet maps inputs through a 1D convolution (kernel size 7) to 160 hidden channels, followed by 12 dilated residual blocks with exponential dilations ($d \in \{1, 2, 4, 8, 16, 32\}$ repeated twice), Squeeze-and-Excitation channel attention \cite{hu2018squeeze}, GroupNorm \cite{wu2018group}, and a masked whole-well context pooling module (Fig.~\ref{fig:v3-architecture}). Target heads output $1+80$ ($\mathrm{POR}$), $1+60$ ($\mathrm{PERM}$), and $1+60$ ($\mathrm{SW}$) default-gate and quantile-bin logits. Models are trained on 3,072-row depth crops with stochastic per-curve gain/offset augmentation and evaluated over complete borehole lengths. Continuous tabular and sequence distributions are combined via a convex mixing weight $\alpha \in [0, 1]$ on the probability simplex, while baseline, joint-state, and sequence gating logits are blended with target-specific weights. All mixing weights and decision thresholds are tuned exclusively on inner training folds.

\begin{figure}[H]
\centering
\includegraphics[width=.96\textwidth]{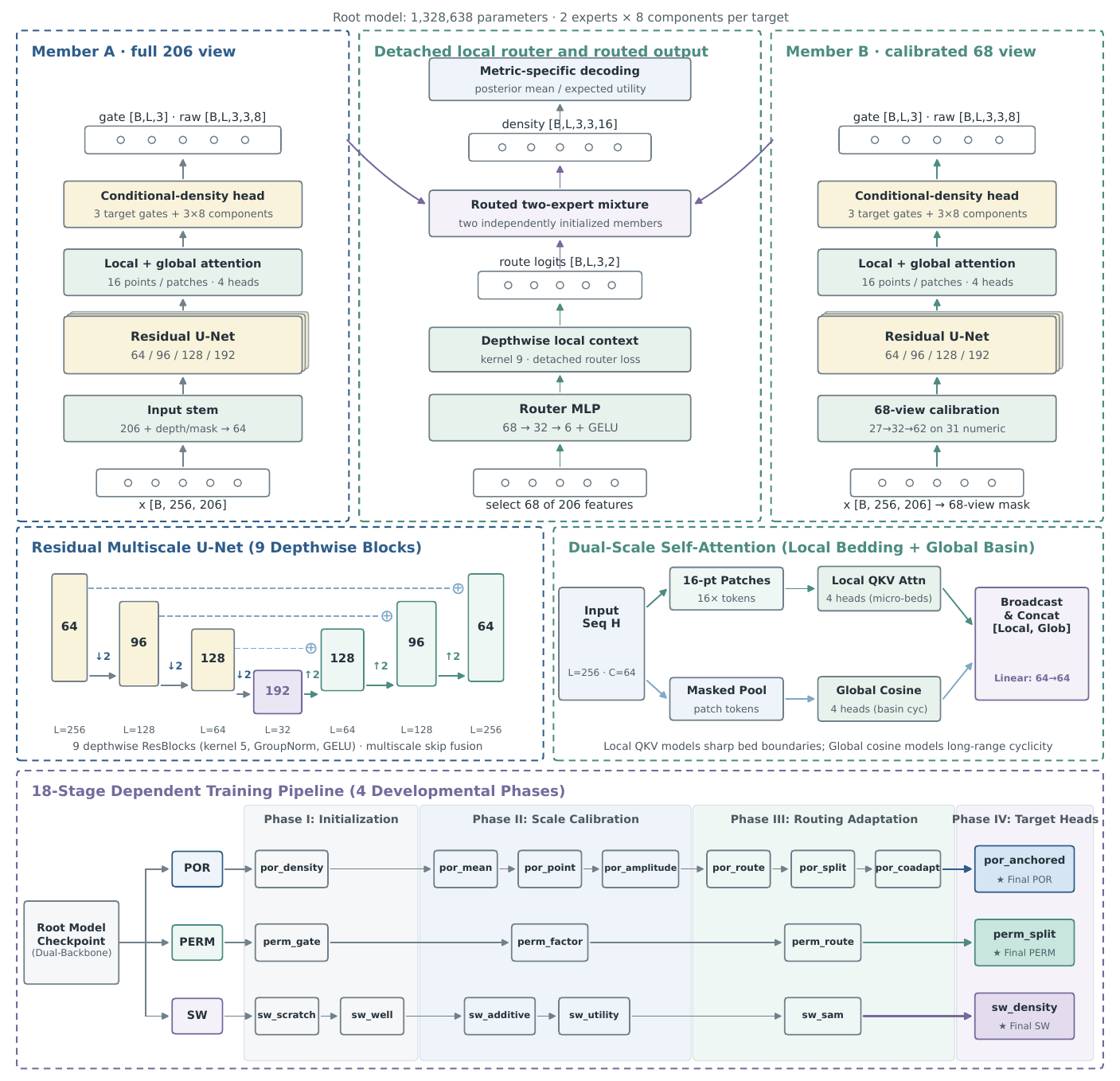}
\caption{Schematic of the v4 dual-backbone conditional-density sequence network and its 18-stage sequential refinement curriculum initialized from the root checkpoint.}
\label{fig:v4-architecture}
\end{figure}

To evaluate higher-capacity deep sequence representations, we formulate the v4 dual-backbone architecture (Fig.~\ref{fig:v4-architecture}), which pairs Member~A (a 206-feature view) with Member~B (a calibrated 68-feature view). Each member combines a 9-block multiscale residual U-Net with dual-scale self-attention: local QKV attention operates within 16-point patches to capture fine bed transitions, while global cosine attention models long-range vertical trends \cite{ronneberger2015unet,vaswani2017attention}. A detached depthwise local router applies two-expert softmax weighting at each depth step, merging eight density components per member into a 16-component routed mixture per target. From the root checkpoint, an 18-stage sequential training curriculum refines the target-specific heads.

\subsection{Controlled experimental protocol}
To separate module-level effects from generational changes across model iterations, all controlled ablations hold the base predictors (GBDT ensembles and WellNet models) and five-fold well-grouped splits fixed. Removing a module restricts only the inputs entering the fusion layer; fusion weights and gating thresholds are re-optimized on inner folds and evaluated out-of-fold. A $2 \times 2$ factorial design additionally quantifies the interaction between sequence distributions and the joint-state gate.

Sensitivity sweeps follow the same frozen-prediction protocol across continuous fusion weights ($\alpha$), gating thresholds ($\tau$), and external GBDT gating weights ($w_{\mathrm{ext}}$). Because inter-well geological variability dominates initialization variance in wireline prediction, base models are averaged across random seeds and spatial uncertainty is estimated via paired borehole-bootstrap resampling ($B=1,000$). To test discretization sensitivity, permeability models are retrained from scratch across $K \in \{30, 60, 120\}$ quantile bins---selected as the primary test case because its multi-order-of-magnitude range and logarithmic utility are most sensitive to binning granularity. Each bin setting uses identical five-fold splits, input features, two random seeds, and 1,200 boosting iterations, evaluated as a two-seed ensemble with paired borehole-bootstrap confidence intervals.

\section{Core offline results}
\label{sec:results}

\subsection{Public reproducibility and transfer boundary}
Table~\ref{tab:core-public} reports performance on the public North Sea Volve benchmark, where all models are trained from scratch on the nine public training wells. The target-specific tree model with a joint $\mathrm{SW}$ gate attains the lowest pooled RMSE (0.10619), reducing error by $4.18\%$ relative to the five-log random-forest baseline (0.11082) and improving on ungated tree regression (0.10789). Per-well results show consistent gains on Wells 100, 103, and 104, with a minor increase on Well 101 reflecting local lithological variation (Supplementary Table~\ref{tab:public-wells}).

\begin{table}[t]
\centering
\caption{Performance on the public Volve/PDDA benchmark for models trained from scratch on the nine public training wells. Lower RMSE indicates higher accuracy.}
\label{tab:core-public}
\small
\begin{tabular}{lc}
\toprule
Model configuration & Pooled RMSE \\
\midrule
Five-log random forest baseline & 0.11082 \\
Target-specific tree regression & 0.10789 \\
Target-specific tree + joint $\mathrm{SW}$ gate & \textbf{0.10619} \\
v4 root dual-backbone & 0.13794 \\
Complete 18-stage v4 chain & 0.14695 \\
\bottomrule
\end{tabular}
\end{table}

\begin{figure}[H]
\centering
\includegraphics[width=0.88\textwidth]{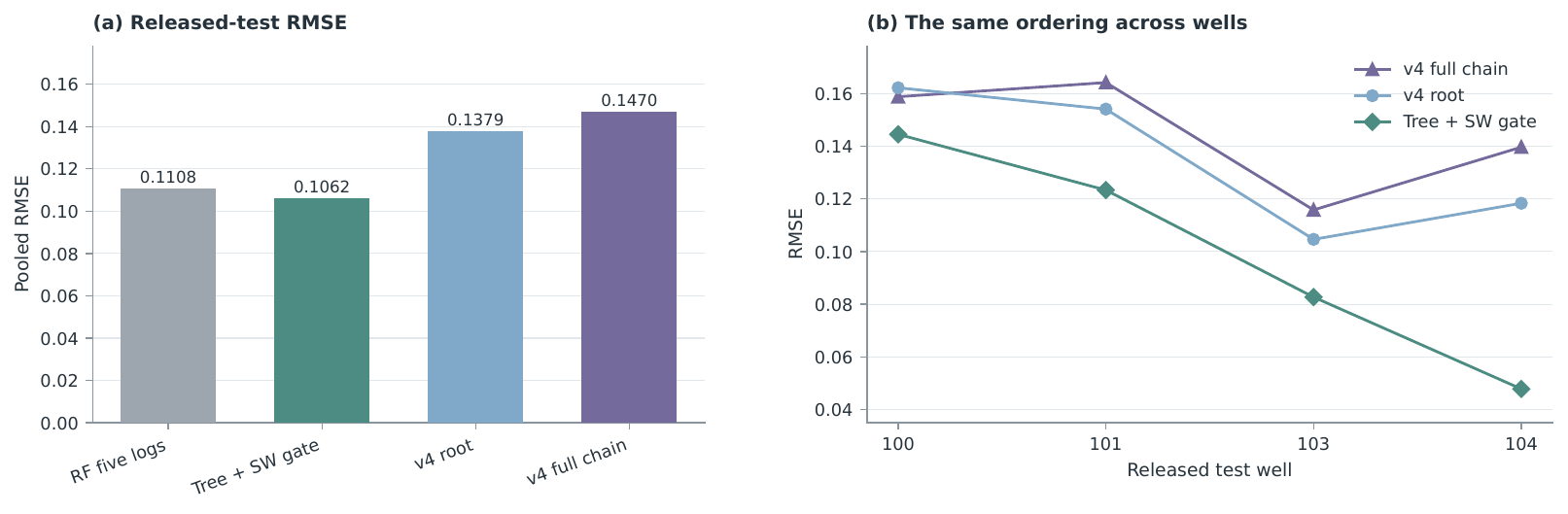}
\caption{Transfer boundary analysis on the public Volve benchmark. (a) Pooled test RMSE comparing v4 sequence models against tree baselines. (b) Per-well test RMSE across the four released boreholes, showing lower error for the tree--gate model on every test well.}
\label{fig:v4-public}
\end{figure}

Training the full 18-stage v4 sequence pipeline from scratch on the nine public wells reveals a clear transfer limit (Table~\ref{tab:core-public} and Fig.~\ref{fig:v4-public}). Although the 18-stage chain reaches a training OOF RMSE of 0.09228, its error rises to 0.14695 on the four released test wells, underperforming both the v4 root dual-backbone (0.13794) and the tree--gate model across every test borehole (Fig.~\ref{fig:v4-public}b). In this data-limited regime, higher network capacity and multi-stage refinement do not offset the small number of training wells.

\subsection{Internal complementarity and generational record}
On the 80-well internal dataset, v3 tree--sequence fusion raises the five-fold well-grouped composite score from 80.88 to 81.63. Paired $95\%$ well-bootstrap confidence intervals for target-level improvements exclude zero across all three properties: $\mathrm{POR}$ $[0.00695, 0.01282]$, $\mathrm{PERM}$ $[0.00734, 0.01082]$, and $\mathrm{SW}$ $[0.00193, 0.00655]$. At the individual borehole level, scores improve in 65, 72, and 47 of the 80 wells for $\mathrm{POR}$, $\mathrm{PERM}$, and $\mathrm{SW}$, respectively, showing that aggregate gains can coexist with substantial per-well dispersion, particularly for $\mathrm{SW}$.

\begin{figure}[htbp]
\centering
\includegraphics[width=0.75\textwidth]{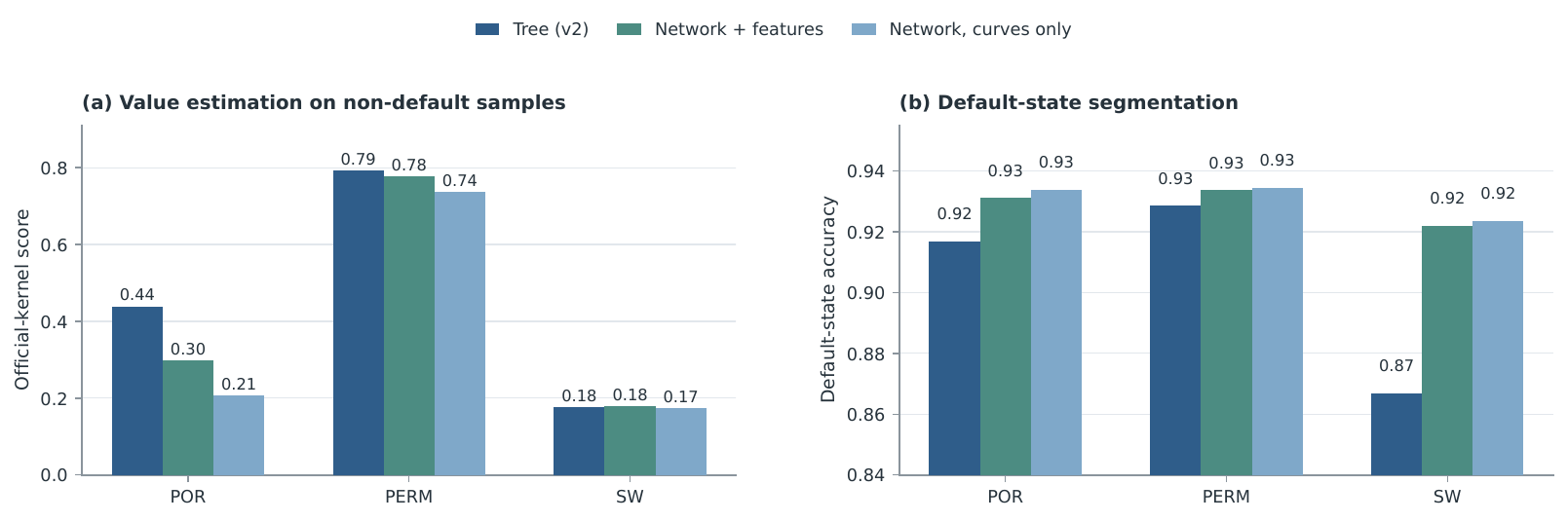}
\caption{Functional complementarity between tree ensembles and sequence networks under identical five-fold well splits. Trees achieve higher continuous utility on non-default reservoir intervals, whereas sequence networks achieve higher default-state classification accuracy, most notably on $\mathrm{SW}$.}
\label{fig:division}
\end{figure}

Figure~\ref{fig:division} illustrates this functional division of labor. Under identical well-grouped folds, the v2 tree model achieves higher continuous utility on non-default intervals ($\mathrm{POR}$ utility 0.438 vs. 0.299 for the feature-augmented network and 0.208 for the curve-only network; $\mathrm{PERM}$ utility 0.792 vs. 0.777 and 0.736, shown rounded to two decimal places in Fig.~\ref{fig:division}a). Conversely, the sequence networks achieve higher boundary classification accuracy, increasing $\mathrm{SW}$ default-state accuracy from 0.867 (v2 tree) to 0.922 (feature-augmented network) and 0.923 (curve-only network; Fig.~\ref{fig:division}b). This contrast aligns with borehole logging physics: point-wise tree models are affected by shoulder-bed distortions and vertical resolution limits across thin beds ($<0.5$\,m), sharp lithologic contacts, and fluid boundaries where single-depth responses are ambiguous. Deep sequence networks integrate broader vertical context to resolve stratigraphic transitions and shaly baffles, whereas tabular trees remain more accurate for continuous multi-sensor regression within thicker, relatively homogeneous pay intervals.

\begin{table}[htbp]
\centering
\caption{Model-family development record on the internal industrial benchmark. OOF scores follow each generation's validation protocol, and blind scores reflect historical platform submissions on the ten hidden test wells.}
\label{tab:core-internal}
\resizebox{\linewidth}{!}{%
\begin{tabular}{llcc}
\toprule
Generation & Architecture description & OOF validation score & Recorded blind score \\
\midrule
v1 & Two-stage CatBoost baseline & 79.4069 & 81.0052 \\
v2 & Target-specific tree baseline & 80.8837 & 82.2718 \\
v3 & Hierarchical tree--sequence fusion & 81.6324 & 83.2579 \\
v4 & Local--global dual-backbone & 81.8910 & 83.9329 \\
v4 & Calibrated dual-backbone & 82.1744 & 83.6076 \\
v4 & Cross-family fusion & \textbf{82.2106} & 83.7159 \\
v4 & Posterior fusion & 82.1906 & 83.6394 \\
v4 & External-gate configuration & 82.1681$^*$ & \textbf{83.9377} \\
\bottomrule
\multicolumn{4}{l}{\footnotesize $^*$Decision thresholds in the external-gate configuration were tuned on validation folds.} \\
\end{tabular}%
}
\end{table}

Table~\ref{tab:core-internal} summarizes performance across all model generations. Cross-family fusion achieves the highest OOF score (82.2106), whereas the external-gate configuration records the highest historical blind score (83.9377). Ranking inversions also appear between protocols: compared with the local--global dual-backbone, the calibrated dual-backbone increases OOF performance by 0.283 points but declines by 0.325 points on the blind wells. Offline cross-validation rankings therefore do not translate one-to-one into blind-well rankings under inter-well shift.

\subsection{Controlled fusion ablation and target heterogeneity}
The controlled full-fusion pipeline reproduces the nested cross-validation score within $2.8 \times 10^{-6}$ points. Table~\ref{tab:controlled-ablation} lists the leave-one-module-out ablation results under frozen base predictors. Removing the tabular tree distribution causes the largest drop ($1.3100$ composite points; $95\%$ CI $[1.1127, 1.5092]$). Sequence gates and sequence distributions contribute $+0.2718$ and $+0.1268$ points, respectively, while the joint-state gate adds $+0.0404$ points.

\begin{table}[htbp]
\centering
\caption{Controlled leave-one-module-out fusion ablations using identical frozen base-learner predictions, candidate action grids, and inner-fold tuning.}
\label{tab:controlled-ablation}
\resizebox{\linewidth}{!}{%
\begin{tabular}{l ccc cc}
\toprule
& \multicolumn{3}{c}{Target utility ($\bar{U}_t$)} & Composite & $\Delta$ Composite ($S$) \\
\cmidrule(lr){2-4}
Experimental arm & $\mathrm{POR}$ & $\mathrm{PERM}$ & $\mathrm{SW}$ & score ($S$) & Full $-$ ablated [95\% CI] \\
\midrule
Full fusion configuration & 0.789300 & 0.903386 & 0.752425 & 81.63236 & --- \\
\quad w/o Joint-state gate & 0.789239 & 0.903015 & 0.751694 & 81.59199 & 0.0404 [0.0133, 0.0692] \\
\quad w/o Sequence gates & 0.786038 & 0.899319 & 0.751520 & 81.36053 & 0.2718 [0.2249, 0.3239] \\
\quad w/o Sequence distributions & 0.789300 & 0.902695 & 0.749493 & 81.50556 & 0.1268 [0.0588, 0.2063] \\
\quad w/o Tabular tree distribution & 0.752674 & 0.897849 & 0.751927 & 80.32240 & 1.3100 [1.1127, 1.5092] \\
\bottomrule
\end{tabular}%
}
\end{table}

Disaggregating these results by target explains why every module yields a positive composite delta ($S$) even when individual target effects are zero or neutral. Because $S = 100(0.30\bar{U}_{\mathrm{POR}} + 0.35\bar{U}_{\mathrm{PERM}} + 0.35\bar{U}_{\mathrm{SW}})$, a gain on a single property can lift the composite total while other properties remain unchanged:
\begin{itemize}
\item Removing the joint-state gate has no statistically distinguishable effect on $\mathrm{POR}$ ($\Delta = 0.000060$; $95\%$ CI $[-0.000394, 0.000553]$).
\item Inner-fold tuning assigns zero weight to sequence distributions for $\mathrm{POR}$ ($\Delta = 0.000000$).
\item The sequence distribution contribution to $\mathrm{PERM}$ is small, with a $95\%$ bootstrap interval spanning zero ($[-0.000005, 0.001434]$).
\end{itemize}
Similarly, the $2 \times 2$ interaction between sequence distributions and the joint-state gate is negligible at the target level ($0.000000$ for $\mathrm{POR}$, $0.000033$ for $\mathrm{PERM}$, and $0.000345$ for $\mathrm{SW}$). Although the composite interaction ($+0.0132$ points; $95\%$ CI $[0.0041, 0.0211]$) is statistically distinguishable from zero, its magnitude does not affect model selection. Composite gains therefore stem from target-selective complementarity rather than uniform improvement across all properties.

\subsection{Hyperparameter sensitivity and ranking stability}
\begin{figure}[t]
\centering
\includegraphics[width=\textwidth]{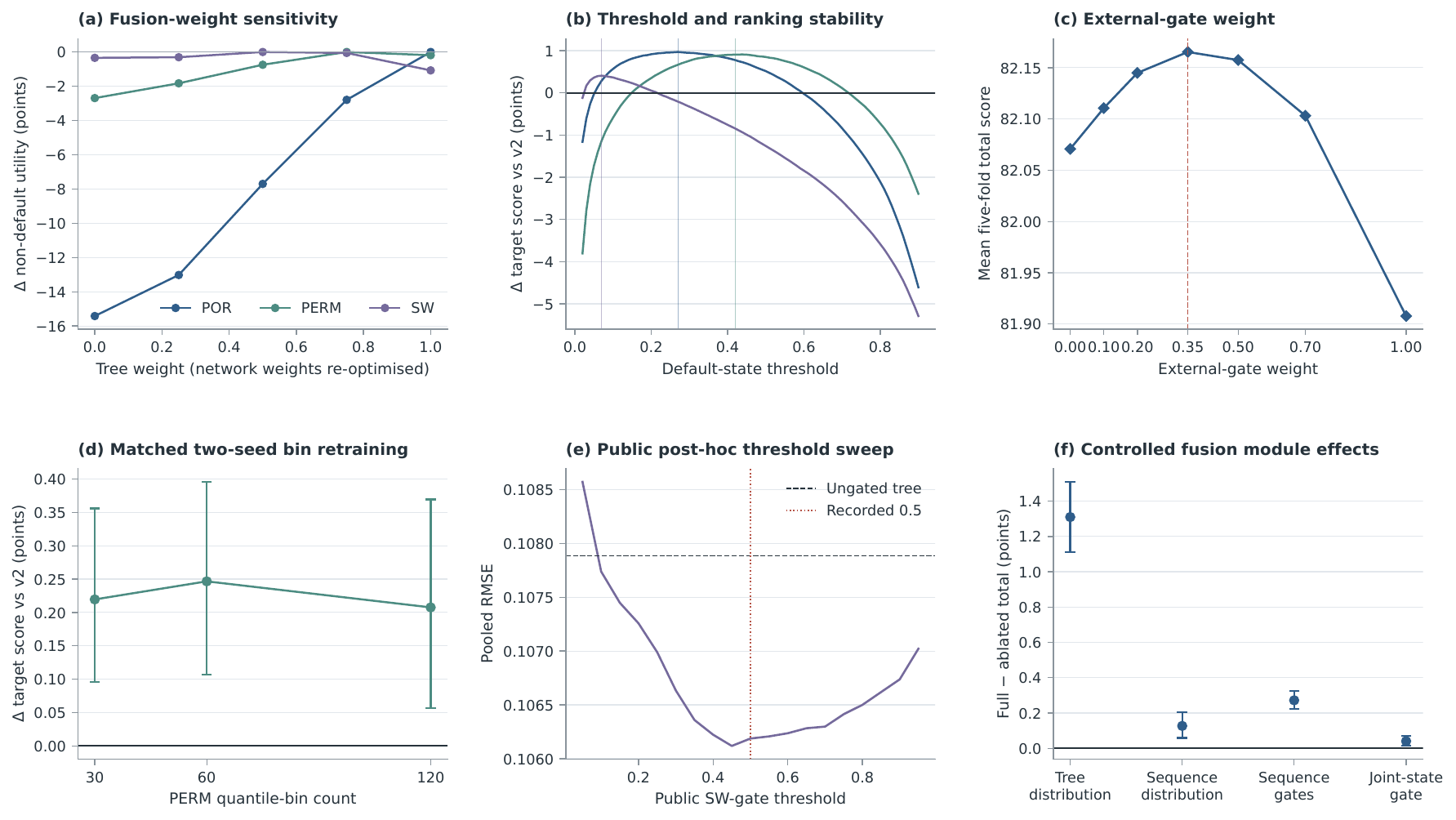}
\caption{Hyperparameter sensitivity and controlled ablation summary. (a) Marginal sensitivity to continuous fusion weights. (b) Decision threshold sweeps relative to the v2 baseline. (c) Frozen external-gate weight sweep across folds. (d) Matched two-seed retraining across $\mathrm{PERM}$ quantile bin counts. (e) Public Volve released-test threshold sweep. (f) Leave-one-module-out ablation effects with paired well-bootstrap $95\%$ confidence intervals.}
\label{fig:sensitivity}
\end{figure}

Figure~\ref{fig:sensitivity} summarizes the parameter sensitivity sweeps. Across all five folds, inner-fold optimization selects identical continuous tree weights ($\alpha_{\mathrm{POR}} = 1.00$, $\alpha_{\mathrm{PERM}} = 0.75$, and $\alpha_{\mathrm{SW}} = 0.50$). Gating thresholds also show low fold-to-fold variance: $\tau_{\mathrm{POR}} \in [0.22, 0.27]$ (0.27 in four folds and 0.22 in one), $\tau_{\mathrm{PERM}} \in [0.41, 0.44]$, and $\tau_{\mathrm{SW}} = 0.07$ in every fold. Under global threshold sweeps, $60.7\%$ and $64.0\%$ of tested thresholds keep the fused model above the v2 baseline for $\mathrm{POR}$ and $\mathrm{PERM}$, respectively, compared with $21.3\%$ for $\mathrm{SW}$ (Fig.~\ref{fig:sensitivity}b). Performance on water saturation is thus considerably more sensitive to gating threshold choice than performance on porosity or permeability.

Sweeping the external-gate weight ($w_{\mathrm{ext}}$) from 0.10 to 0.50 improves mean five-fold performance over the unblended model ($w_{\mathrm{ext}} = 0$) in every fold. The setting $w_{\mathrm{ext}} = 0.35$ achieves the highest mean five-fold score (82.165 vs. 82.071 at $w_{\mathrm{ext}} = 0$), whereas using the external gate alone ($w_{\mathrm{ext}} = 1.0$) lowers the score to 81.908 (Fig.~\ref{fig:sensitivity}c). Per-fold optima span $[0.20, 0.50]$, indicating that moderate blending is beneficial across a broad weight range rather than reliant on a narrow optimum.

On the public Volve benchmark, 18 of 19 evaluated $\mathrm{SW}$ thresholds improve pooled RMSE over ungated tree regression (Fig.~\ref{fig:sensitivity}e). The post-hoc minimum occurs at $\tau = 0.45$ (RMSE 0.106118), differing from the default $\tau = 0.50$ setting by only 0.000069 and confirming low sensitivity of pooled accuracy to the gating threshold.

Matched retraining of permeability models across $K \in \{30, 60, 120\}$ quantile bins yields $\mathrm{PERM}$ utilities of 0.89662, 0.89689, and 0.89650, respectively (Fig.~\ref{fig:sensitivity}d). Although 60 bins ranks first in four of five folds ($92.4\%$ of bootstrap resamples), differences across bin counts are small: $30 - 60$ bins gives $-0.000271$ ($95\%$ CI $[-0.000600, 0.000098]$), and $60 - 120$ bins gives $+0.000390$ ($95\%$ CI $[0.000103, 0.000704]$). Increasing discretization density beyond 60 bins provides no additional gain.

\section{Negative and neutral controls}
\label{sec:negative}
Table~\ref{tab:negative} consolidates the negative and neutral controls observed during model development. Substituting a 60-bin continuous distribution for $\mathrm{SW}$ changes utility from 0.7484 to 0.7475 (with the $95\%$ CI spanning zero), indicating that $\mathrm{SW}$ gains derive primarily from default-state classification rather than continuous distribution refinement. Finer action-grid spacing, post-hoc Platt calibration, median filtering, and fixed-transition Hidden Markov Models (HMMs) \cite{rabiner1989hmm} likewise yield no consistent improvement, as post-hoc smoothing blurs thin reservoir beds. Integrating Dynamic Time Warping (DTW) curve alignment shifts the internal composite score from 81.63 to 81.64, well within bootstrap variability. On the public Volve dataset, the joint $\mathrm{SW}$ gate slightly increases RMSE on Well 101, and the 18-stage v4 chain trails the tree baseline on all four test boreholes.

\begin{table}[t]
\centering
\caption{Summary of negative and neutral controls observed across the internal and public benchmarks.}
\label{tab:negative}
\footnotesize
\begin{tabular}{>{\raggedright\arraybackslash}p{.28\textwidth}>{\raggedright\arraybackslash}p{.38\textwidth}>{\raggedright\arraybackslash}p{.24\textwidth}}
\toprule
Investigated technique & Empirical observation & Interpretation \\
\midrule
$\mathrm{SW}$ 60-bin distribution & Utility: 0.7484 $\to$ 0.7475 & Default-state atom dominates continuous spread \\
DTW curve alignment & Score: 81.63 $\to$ 81.64 & Negligible gain within bootstrap noise \\
Public $\mathrm{SW}$ gate (Well 101) & RMSE: 0.12295 $\to$ 0.12334 & Inter-well geological heterogeneity \\
Complete v4 chain on Volve & RMSE: 0.14695 vs. 0.10619 (tree) & Overfitting in data-limited regime \\
\bottomrule
\end{tabular}
\end{table}

\section{Discussion}
\label{sec:discussion}
Our results show that well-log prediction models benefit from aligning architectural inductive biases and decision rules with petrophysical label structure and deployment metrics. Gradient-boosted trees perform accurately in localized multi-sensor regression, deep sequence networks capture vertical stratigraphic continuity for boundary gating, and expected-utility decoding aligns scalar outputs with asymmetric tolerance bands. Physically, this division corresponds to rock-column geometry: sequence models resolve thin permeable beds, fluid contacts, and sharp lithologic boundaries affected by shoulder-bed distortions, whereas tabular trees maintain higher precision inside thicker, homogeneous reservoir zones. Controlled ablations confirm that these contributions are target-specific: sequence distributions are unused for $\mathrm{POR}$, while sequence gates still improve $\mathrm{POR}$ default-state identification.

The cross-regime experiments also highlight clear limits to architectural scaling. Well-grouped cross-validation removes intra-well spatial leakage but cannot fully anticipate inter-basin shifts or calibration changes across blind wells. The degradation of the 18-stage v4 sequence chain on the nine-well Volve dataset demonstrates that high-capacity neural pipelines require sufficient borehole diversity to generalize; in sparse-well settings, target-specific trees with domain-informed gating provide more reliable accuracy.

\subsection{Operational scope and practical deployment}
This study addresses retrospective, post-drilling formation evaluation on wireline logs through data-driven modeling informed by rock-physics features, physical bounds, and default-state stratification. In field workflows, such models are intended to support and accelerate expert petrophysical interpretation rather than replace core calibration. Practical deployment therefore benefits from ongoing input-drift monitoring, predictive uncertainty tracking, and periodic recalibration against core measurements and well-test data. Extending the metric-aligned fusion framework to real-time logging-while-drilling workflows or physics-constrained multi-phase models remains an open direction for future work.

\section{Conclusions}
\label{sec:conclusions}
We evaluated a modular, tolerance-aware framework for reservoir property prediction from wireline logs across public and industrial field benchmarks. On the public Volve dataset, a target-specific tree model with joint $\mathrm{SW}$ gating achieves a pooled RMSE of 0.10619, outperforming both the five-log random-forest baseline (0.11082) and a from-scratch 18-stage deep sequence chain (0.14695). On the 80-well internal dataset, hierarchical tree--sequence fusion raises the five-fold well-grouped composite score from 80.88 to 81.63. Controlled ablations and sensitivity sweeps show that these gains reflect target-selective complementarity between tabular value regression and sequence boundary gating, while identifying threshold sensitivity in $\mathrm{SW}$, ranking inversions between OOF and blind wells, and data-regime transfer limits for high-capacity sequence models.

\section*{CRediT authorship contribution statement}
\textbf{Minjie Chen}: Conceptualization, Methodology, Software, Validation, Formal analysis, Investigation, Data curation, Writing -- original draft, Writing -- review \& editing. \textbf{Jiawei Xin}: Conceptualization, Methodology, Software, Validation, Formal analysis, Investigation, Writing -- review \& editing. \textbf{Chengfeng Wu}: Investigation, Data curation, Resources, Supervision, Writing -- review \& editing. \textbf{Linzhu Li}: Conceptualization, Methodology, Supervision, Writing -- review \& editing.

\section*{Declaration of competing interests}
The authors declare that they have no known competing financial interests or personal relationships that could have appeared to influence the work reported in this paper.

\section*{Declaration of generative AI and AI-assisted technologies}
The authors used generative AI tools for language refinement, code inspection, and manuscript formatting. All outputs were reviewed and edited by the authors, who take full responsibility for the content of the publication.

\section*{Data availability}
Public Volve/PDDA data are available through the SPWLA PDDA SIG repository \cite{pddasig2021}, subject to the Equinor Volve license \cite{volve2018}. Internal benchmark data can be requested from the competition organizers at \url{mailto:aicomp@petrochina.com.cn}, subject to organizational approval and governance restrictions. Aggregated results, public predictions, and reproduction scripts accompany the supplementary material.

\section*{Reproducibility note}
The code, reproduction pipeline, sensitivity scripts, and experimental artifacts are available on GitHub at \url{https://github.com/whiteicey/welllog-reservoir-hybrid}. The public benchmark entry script ({\small\path{reproduce_public_validation.py}}) resides in {\small\path{reproducibility/public_volve/}}, while archived sensitivity and ablation scripts, configurations, environment records, and output hashes are stored under {\small\path{experiments/ablation_sensitivity/}}.

\section*{Acknowledgments}
The authors thank the SPWLA PDDA SIG and Equinor for releasing the Volve dataset, and the Kunlun Big Model competition organizers for providing the internal industrial benchmark.

\section*{Funding}
This research did not receive any specific grant from funding agencies in the public, commercial, or not-for-profit sectors.

\bibliographystyle{elsarticle-num}
\begingroup
\small
\setlength{\bibsep}{2.5pt}
\bibliography{refs}
\endgroup
\clearpage
\setcounter{section}{0}
\setcounter{figure}{0}
\setcounter{table}{0}
\renewcommand{\thesection}{S\arabic{section}}
\renewcommand{\thefigure}{S\arabic{figure}}
\renewcommand{\thetable}{S\arabic{table}}
\renewcommand{\theHsection}{S\arabic{section}}
\renewcommand{\theHfigure}{S\arabic{figure}}
\renewcommand{\theHtable}{S\arabic{table}}
\begin{center}
{\Large\bfseries Supplementary Material\par}
\vspace{0.5em}
{\normalsize Tolerance-Aware Reservoir Property Prediction from Wireline Logs:\\Representation Complementarity, Decision Sensitivity, and Offline Transfer\par}
\end{center}
\vspace{1em}
\section{Public Volve benchmark extended details}
\label{sec:supp-public}
\begin{figure}[H]
\centering
\includegraphics[width=\textwidth]{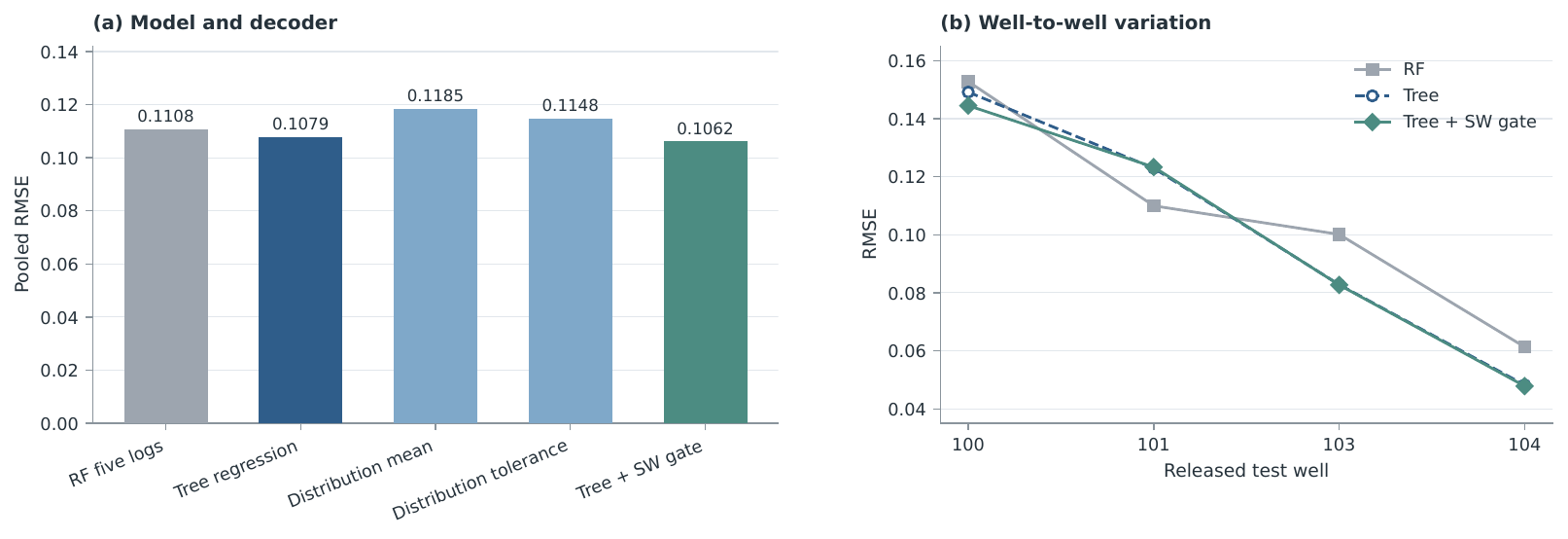}
\caption{Public Volve performance comparison. (a) Pooled RMSE across model variants, with the target-specific tree plus joint $\mathrm{SW}$ gate achieving the lowest error (0.10619). (b) Per-well RMSE across the four released test wells, illustrating inter-well geological variation.}
\label{fig:supp-public}
\end{figure}

This section presents extended results for the public North Sea Volve benchmark across nine training boreholes and four released test boreholes. All models were trained from scratch without internal industrial data or pretrained weights. Table~\ref{tab:public-metrics} and Fig.~\ref{fig:supp-public} compare pooled RMSE and auxiliary tolerance diagnostics across five model variants, and Table~\ref{tab:public-wells} reports per-well RMSE across the four test boreholes.

\begin{table}[htbp]
\centering
\caption{Public Volve reproducibility check. RMSE is pooled over VSH, PHIF, and SW. Auxiliary tolerance is $\max(0,1-|a-y|/[c(|y|+10^{-7})])$, with $c=0.08$ for PHIF and $c=0.05$ for SW; it is not the contest's primary RMSE metric. Tolerance actions use 600 grid points between each target's bin representatives.}
\label{tab:public-metrics}
\small
\resizebox{\textwidth}{!}{%
\begin{tabular}{l ccccc}
\toprule
Variant & RMSE & PHIF RMSE & SW RMSE & PHIF tol. & SW tol. \\
\midrule
RF, five logs & 0.11082 & 0.02635 & 0.15773 & 0.33926 & 0.38002 \\
Tree regression & 0.10789 & 0.02443 & 0.16040 & 0.40916 & 0.26649 \\
Distribution, mean & 0.11847 & 0.02474 & 0.17629 & 0.48631 & 0.02209 \\
Distribution, tolerance action & 0.11480 & 0.02546 & 0.17195 & 0.51583 & 0.19359 \\
Tree regression + joint SW gate & 0.10619 & 0.02443 & 0.15696 & 0.40916 & 0.46368 \\
\bottomrule
\end{tabular}}
\end{table}

\begin{table}[htbp]
\centering
\caption{Per-well RMSE for the public baseline, target-specific regression, and the joint SW gate. A pooled improvement need not occur in every well.}
\label{tab:public-wells}
\small
\setlength{\tabcolsep}{12pt}
\begin{tabular}{l cccc}
\toprule
Variant & Well 100 & Well 101 & Well 103 & Well 104 \\
\midrule
RF, five logs & 0.15282 & 0.10997 & 0.10013 & 0.06132 \\
Tree regression & 0.14917 & 0.12295 & 0.08280 & 0.04823 \\
Tree + joint SW gate & 0.14452 & 0.12334 & 0.08271 & 0.04783 \\
\bottomrule
\end{tabular}
\end{table}

For historical context, top entries in the 2021 SPWLA PDDA competition \cite{fu2024contest} reported pooled RMSEs of 0.0525 (UTFE, linear regression with domain feature engineering), 0.0602 (MoLPhy, physics-guided ensemble), and 0.0634 (Tomsk, deep neural network), compared with the official PDDA random-forest baseline of 0.11718 \cite{pddasig2021}. Because those published entries employed distinct pipelines, manual calibrations, and development protocols, they serve as reference points for benchmark scale alongside our isolated from-scratch reproduction.

\section{Detailed target breakdown of the public v4 boundary case}
\label{sec:supp-v4}
To characterize the behavior of high-capacity sequence models under limited borehole counts, the complete 18-stage v4 pipeline was trained from scratch on the nine public training wells. The terminal heads ({\small\texttt{por\_anchored}}, {\small\texttt{perm\_split}}, and {\small\texttt{sw\_density}}) predict $\mathrm{PHIF}$, $\mathrm{SW}$, and $\mathrm{VSH}$, respectively, with checkpoints selected across three well-grouped folds by validation loss.

\begin{table}[H]
\centering
\caption{Target-level RMSE on the public Volve released test set.}
\label{tab:supp-v4-targets}
\small
\resizebox{\linewidth}{!}{%
\begin{tabular}{lcccc}
\toprule
Model configuration & Pooled RMSE & $\mathrm{PHIF}$ RMSE & $\mathrm{SW}$ RMSE & $\mathrm{VSH}$ RMSE \\
\midrule
Tree + joint $\mathrm{SW}$ gate & \textbf{0.10619} & \textbf{0.02443} & \textbf{0.15696} & \textbf{0.09270} \\
v4 root dual-backbone & 0.13794 & 0.03532 & 0.16660 & 0.16756 \\
Complete 18-stage v4 chain & 0.14695 & 0.03528 & 0.18806 & 0.16785 \\
v4 full chain (training OOF) & 0.09228 & 0.02415 & 0.12788 & 0.09278 \\
\bottomrule
\end{tabular}%
}
\end{table}

\begin{table}[H]
\centering
\caption{Per-well test RMSE comparing the complete 18-stage v4 chain and the target-specific tree--gate model.}
\label{tab:supp-v4-wells}
\small
\begin{tabular}{lcc}
\toprule
Test borehole & Complete 18-stage v4 chain & Tree + joint $\mathrm{SW}$ gate \\
\midrule
Well 100 & 0.15879 & \textbf{0.14452} \\
Well 101 & 0.16418 & \textbf{0.12334} \\
Well 103 & 0.11580 & \textbf{0.08271} \\
Well 104 & 0.13965 & \textbf{0.04783} \\
\bottomrule
\end{tabular}
\end{table}

As shown in Tables~\ref{tab:supp-v4-targets} and \ref{tab:supp-v4-wells}, the 18-stage chain exhibits a marked training-to-test gap: despite a training OOF RMSE of 0.09228 across the nine training wells, test RMSE increases to 0.14695, with the tree--gate baseline achieving lower error on all four test boreholes. This gap reflects overfitting to the limited geological diversity of the nine-well training set.

\section{Extended model-family development trajectory}
\label{sec:supp-trajectory}
\begin{figure}[H]
\centering
\includegraphics[width=\textwidth]{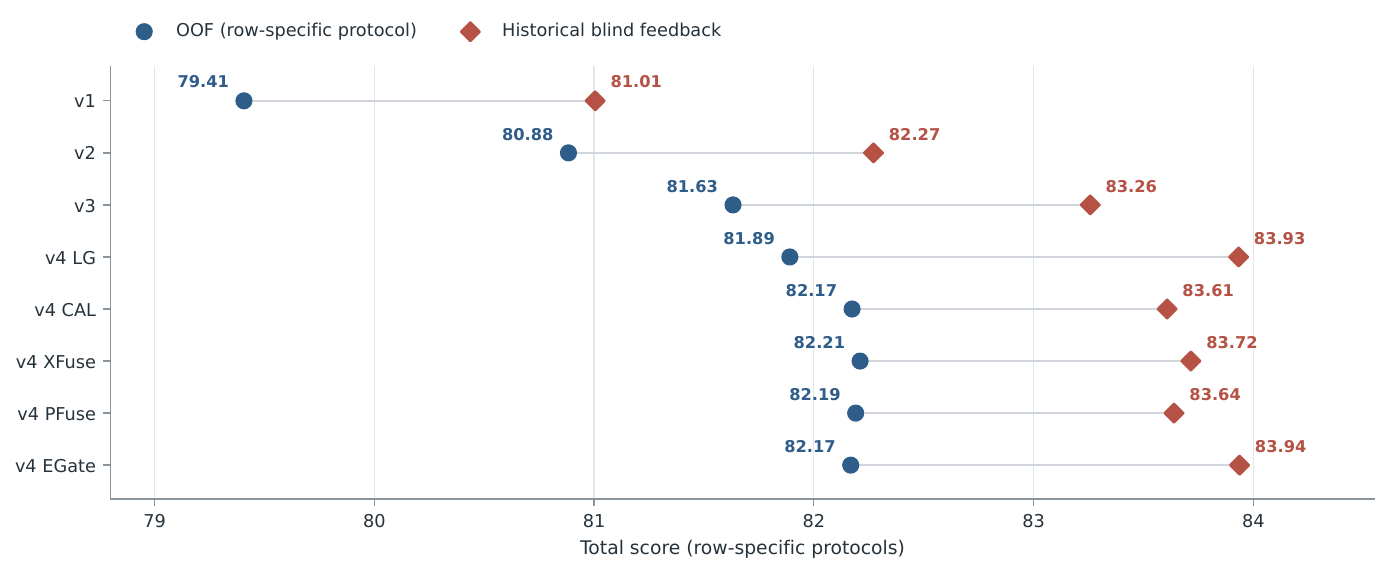}
\caption{Progression of internal model generations across five-fold OOF validation and historical blind test submissions, illustrating ranking inversions between OOF and blind evaluations.}
\label{fig:supp-model-family}
\end{figure}

Figure~\ref{fig:supp-model-family} displays the progression across model generations (v1 through v4) on the internal industrial benchmark. Because earlier and later generations used different developmental estimators, this figure summarizes historical progression across project milestones alongside the controlled ablations in the main text.

\section{Exploratory transfer and robustness diagnostics}
\label{sec:supp-exploratory}

\subsection{Type-well matching and dynamic time warping}
We tested whether curve-shape similarity could improve local transfer by integrating Dynamic Time Warping (DTW) type-well matching on standardized gamma-ray and multi-log sequences into the fusion layer, restricting candidate neighbors to the permitted training folds. DTW-assisted fusion changed the internal composite score from 81.6324 to 81.6421 ($+0.01$ points), within bootstrap noise. On the Volve benchmark, training on the two nearest wells reduced $\mathrm{PHIF}$ RMSE from 0.02137 to 0.01967 while increasing $\mathrm{SW}$ RMSE from 0.08828 to 0.16501. Nearest-neighbor transfer is therefore property-dependent rather than consistently beneficial across targets.

\subsection{Distribution drift and Kolmogorov--Smirnov analysis}
\begin{figure}[H]
\centering
\includegraphics[width=\textwidth]{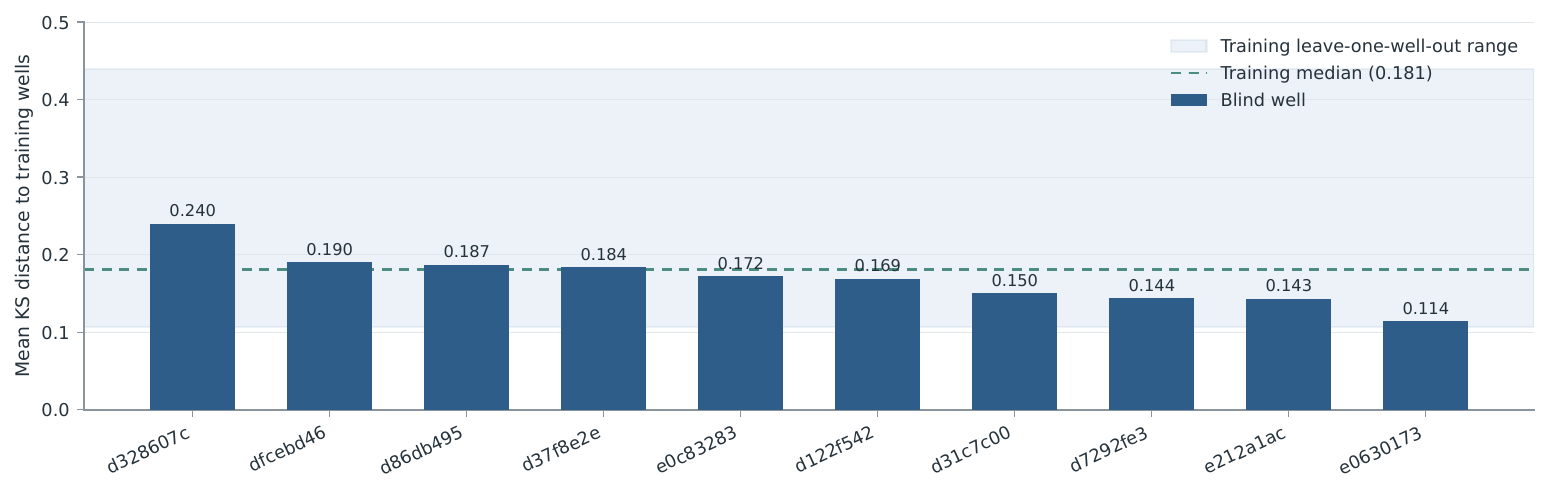}
\caption{Mean Kolmogorov--Smirnov (KS) input drift for the ten blind test wells relative to the training population, compared with the training leave-one-well-out range.}
\label{fig:supp-drift}
\end{figure}

To test whether blind-well ranking inversions stemmed from anomalous input curve drift, we computed the two-sample Kolmogorov--Smirnov (KS) distance per logging channel between each of the ten blind wells and the training population. Figure~\ref{fig:supp-drift} compares the resulting mean KS distances against the leave-one-well-out reference range of the training set.

Every blind well falls within the inter-well KS dispersion observed across the training set. The OOF--blind divergence is therefore more plausibly driven by inter-well label shift or local core-calibration differences than by anomalous sensor input drift.

\subsection{Synthetic sensor perturbation probe}
To assess resilience to logging tool miscalibration, we applied synthetic random gain ($\pm 10\%$) and offset ($\pm 5\%$) perturbations to input curves during evaluation. Without perturbation augmentation during training, the percentage-scaled $\mathrm{SW}$ score ($100\,\bar{U}_{\mathrm{SW}}$) declined by 0.694 points under stress testing. Adding stochastic gain/offset augmentation during training reduced this drop to 0.033 points while leaving the unperturbed score nearly unchanged (74.739 vs. 74.844). While this augmentation improves stability under the tested synthetic shifts, field-wide instrument robustness still requires validation on independently calibrated boreholes.

\section{Evidence protocols and uncertainty quantification}
\label{sec:supp-protocols}
The analyses distinguish three complementary forms of empirical uncertainty:
\begin{enumerate}
\item \textbf{Spatial well-bootstrap confidence intervals}: Paired bootstrap resampling ($B=1,000$) resamples entire boreholes with replacement, quantifying spatial sampling variability conditional on the fitted model weights.
\item \textbf{Random seed handling}: In the matched $\mathrm{PERM}$ bin-count experiments ($K \in \{30, 60, 120\}$), each configuration uses the same two fixed seeds, five-fold splits, and 1,200 boosting iterations, evaluated as a two-seed ensemble. Because the stored baseline fusion OOF arrays are pre-averaged across seeds, between-seed variance is not separately decomposed from well-level bootstrap variance.
\item \textbf{Post-hoc sensitivity sweeps}: Sweeps over mixing weights, gating thresholds, and bin counts assess local stability on existing folds rather than forming independent blind tests.
\end{enumerate}

\end{document}